\documentclass{article}
\usepackage{spconf,amsmath,graphicx,hyperref,booktabs}

\title{Does Bias Jump at the Modality Boundary in LLM-based ASR?}
\name{Bo Su$^{1}$, Ziyao Chen$^{2}$, Ruiyang Xu$^{3}$, Shimeng Dai$^{4}$,
      Xinyu Qiu$^{3}$, Chuhong Xu$^{5}$, Zhe-chen Guo$^{6}$}
\address{%
  $^{1}$Indiana University \quad
  $^{2}$University of California, San Diego \quad
  $^{3}$Northeastern University \\
  $^{4}$Michigan State University \quad
  $^{5}$Sofia University \quad
  $^{6}$Northwestern University}
\begin{document}
%\ninept
%
\maketitle
\begin{abstract}
Speech recognition performs unevenly across speaker groups, but it is unclear how these disparities change when speech representations enter a language model. We study this transition in LLM-based ASR, where a trainable projector connects a frozen speech encoder to a frozen language model, by probing representations from the encoder through the projector into the language model. We control temporal resolution, probe capacity, and feature width, normalise disparity by recognition error, and include an untrained projector as a reference. Recognition improves through the encoder, but disparity shows no consistent increase across the projector. Projector outputs do not resemble readable text under nearest token lookup, and apparent group differences in insertion errors are driven by individual speakers. Matched probes and speaker-level analysis are therefore essential before attributing disparity to the modality boundary.
\end{abstract}

\section{Introduction}
\label{sec:intro}

A common design for LLM-based ASR connects a frozen self-supervised speech
encoder to a frozen language model through a small trainable
\emph{projector}~\cite{ma2024slam}. Training only the projector is efficient,
and it makes the projector the sole module adapted to speech.

This design raises a fairness question. ASR performance varies across speaker
groups~\cite{koenecke2020racial,feng2021quantifying,dheram2022fairness}, and
accent remains a persistent source of variation~\cite{hinsvark2021accented}
even in large models~\cite{radford2023whisper}. When both backbones are
frozen, the projector is the natural place to ask whether adaptation
preserves, reduces, or amplifies these disparities.

Existing work examines either side of this transition. Linear probes are a
standard tool for examining intermediate
representations~\cite{alain2016probes,pasad2021layerwise,yang2021superb},
although probe results depend on the measurement
procedure~\cite{belinkov2022probing,hewitt2019control}. Layer-wise probing of
self-supervised speech encoders reveals group disparities from the earliest
layers, strongest where recognition is
best~\cite{herron2026where,herron2026phoneme}, and deeper acoustic
representations separate by accent and first
language~\cite{prasad2020accents,cheng2026distance}. These analyses end at
the encoder output. At the system level, replacing a conventional decoder
with an LLM reshapes group disparity without uniformly reducing
it~\cite{ginjala2026llm}, but such comparisons cannot isolate the projector's
contribution. Nearest-token analyses of adapter outputs in spoken language
models report predominantly English wordpieces~\cite{ogunremi2025transcribe},
and intermediate outputs have been read as noisy text that the LLM
denoises~\cite{burdisso2026text}; whether these interpretations apply to a
projector-only system is open.

We connect these perspectives by extending layer-wise fairness probing across
the \emph{modality boundary}, from the encoder through the downsampler and
projector into the early language-model layers, while holding the encoder,
language model, data, and objective fixed. Unlike the frozen backbones, the
projector is trained directly on the ASR objective. This motivates our central
question: does task-specific training at this boundary increase group
disparity?

We introduce a controlled protocol for comparing representations across this
boundary. It matches temporal resolution, probe capacity, and feature width,
normalises disparity by recognition error, and includes an untrained projector
as a reference. An apparent disparity increase disappears once probe
dimensions are matched. Nearest-token and speaker-level analyses further show
why probe capacity and speaker variation matter when attributing bias to the
projector.

\section{Method}
\label{sec:method}

\subsection{System under study}
\label{ssec:system}

\begin{figure}[t]
  \centering
  \includegraphics[width=\linewidth]{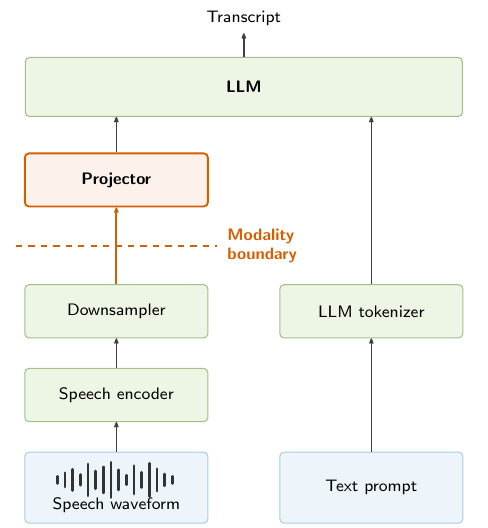}
    \caption{\textbf{Probing the modality boundary.} The highlighted transition connects the downsampler output (\texttt{ds}) to the projector output (\texttt{proj}). Only the projector is trained; the speech encoder and LLM are frozen. The text path includes token embedding lookup.}
  \label{fig:arch}
\end{figure}

We study the SLAM-ASR architecture~\cite{ma2024slam} shown in
Fig.~\ref{fig:arch}. WavLM-Large~\cite{chen2022wavlm} produces
1024-dimensional representations at 20\,ms intervals across 24 layers. A
downsampler concatenates $k$ consecutive frames into one audio token, and a
two-layer MLP projects it into the language model's input space. The projector
has 13.6\,M parameters at $k{=}5$. Both backbone models remain frozen. The
training loss applies only to transcript tokens, so the projector learns through
the ASR objective without explicit supervision on speaker attributes.

\subsection{Measurement points and curves}
\label{ssec:points}

Figure~\ref{fig:arch} highlights the boundary under study. We distinguish the
downsampler output (\texttt{ds}) from the projector output (\texttt{proj}) to
separate compression from projection. Encoder representations are mean-pooled
onto the audio-token grid, whereas the downsampler concatenates frames. The
step from \texttt{enc24} to \texttt{ds} therefore reflects a change in pooling
and retained detail; our boundary comparison focuses on \texttt{ds} to
\texttt{proj}.

At each point, a linear probe predicts the character spoken in each window,
using labels obtained by CTC forced alignment. Two speaker-disjoint folds
ensure that each frame is evaluated by a probe trained on other speakers.
Because probe capacity can affect interpretation~\cite{hewitt2019control,voita2020mdl},
we evaluate both raw and dimension-matched features. Recognition quality is
measured by macro-averaged frame error. Following~\cite{herron2026where},
group disparity is
\begin{equation}
\mathrm{DV\text{-}bias} = \frac{1}{|G|}\sum_{g \in G}
\bigl| \mathrm{Err}_g - \mathrm{Err} \bigr|,
\label{eq:dvbias}
\end{equation}
where $G$ is the set of speaker groups, $\mathrm{Err}_g$ is group error, and
$\mathrm{Err}$ is overall error. We report this quantity normalised by overall
error. We also compare group rankings with those at the final encoder layer
to assess whether projection changes which groups are best recognised.

\begin{figure*}[t]
  \centering
  \includegraphics[width=\linewidth]{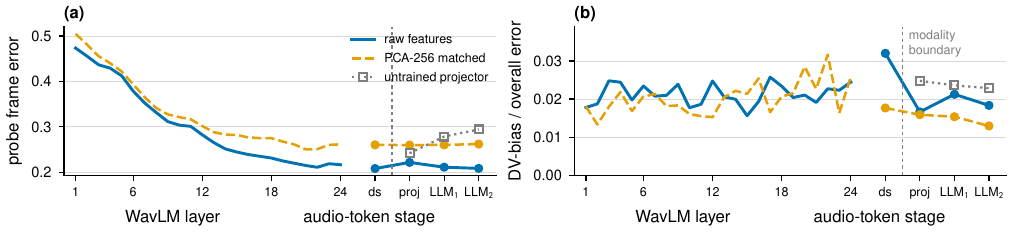}
      \caption{\textbf{Recognition and disparity across the modality boundary.} (a) Probe frame error and (b) relative DV-bias for $k{=}5$, using one training run. Dimension matching removes the local rise at raw \texttt{ds}; the matched disparity curve shows no boundary increase, and post-boundary values stay within the range spanned by the encoder layers. Grey denotes the untrained-projector control.}
  \label{fig:curve}
\end{figure*}

% Original table data preserved; caption edited for the polished manuscript.
\begin{table*}[t]
\centering
\small
\caption{\textbf{Boundary disparity across compression rates and training durations.} Relative DV-bias for raw and PCA-matched features, alongside system WER. The direction of change from \texttt{ds} to \texttt{proj} varies across configurations. ``untr.'' denotes the untrained projector; ``ep'' denotes training epochs.}
\label{tab:boundary}
\begin{tabular}{lrrrrrrrr}
\toprule
& & \multicolumn{4}{c}{raw features} & \multicolumn{3}{c}{PCA-256 matched} \\
\cmidrule(lr){3-6}\cmidrule(lr){7-9}
system & WER (\%) & enc24 & ds & proj & untr. & ds & proj & untr. \\
\midrule
$k{=}2$, 3 ep & 7.85 & 0.012 & 0.017 & 0.014 & 0.014 & 0.015 & 0.013 & 0.013 \\
$k{=}2$, 8 ep & 3.87 & 0.012 & 0.015 & 0.017 & 0.016 & 0.015 & 0.019 & 0.016 \\
$k{=}5$, 3 ep & 18.75 & 0.024 & 0.032 & 0.017 & 0.025 & 0.018 & 0.016 & 0.009 \\
$k{=}10$, 3 ep & 16.39 & 0.017 & 0.023 & 0.025 & 0.022 & 0.020 & 0.025 & 0.018 \\
\bottomrule
\end{tabular}
\end{table*}

% Original table data preserved; caption edited for the polished manuscript.
\begin{table}[t]
\centering
\small
\caption{\textbf{ASR errors by first-language group, $k{=}5$.} S2 is the LLM-based system; S1 is the CTC reference. The S2 breakdown reports substitution, insertion, and deletion rates. Figure~\ref{fig:speakers} shows the speaker variation behind the group insertion means.}
\label{tab:wer}
\begin{tabular}{lrrrrr}
\toprule
& \multicolumn{2}{c}{WER (\%)} & \multicolumn{3}{c}{S2 error breakdown (\%)} \\
\cmidrule(lr){2-3}\cmidrule(lr){4-6}
L1 group & S2 & S1 & sub & ins & del \\
\midrule
English & 17.3 & 2.2 & 13.5 & 2.56 & 1.26 \\
Korean & 17.4 & 2.7 & 13.3 & 3.19 & 0.93 \\
Mandarin & 17.6 & 2.7 & 13.6 & 3.09 & 0.83 \\
Arabic & 18.3 & 2.6 & 13.0 & 4.35 & 0.93 \\
Spanish & 19.8 & 2.6 & 13.9 & 4.84 & 1.12 \\
Hindi & 20.4 & 2.6 & 13.9 & 5.28 & 1.23 \\
Vietnamese & 20.5 & 2.8 & 13.9 & 5.81 & 0.76 \\
\midrule
macro & 18.7 & 2.6 & 13.6 & 4.15 & 1.01 \\
\bottomrule
\end{tabular}
\end{table}

\begin{figure}[t]
  \centering
  \includegraphics[width=\linewidth]{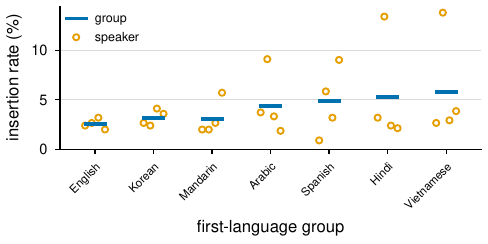}
    \caption{\textbf{Speaker variation within group insertion rates.} Group means (blue) and individual speakers (orange) for $k{=}5$. A single speaker drives several elevated group means; without that speaker, every non-native group mean falls between 2.2\% and 3.4\%, close to the 2.6\% of the English group.}
  \label{fig:speakers}
\end{figure}

\subsection{Four controls at the boundary}
\label{ssec:controls}

The boundary changes both the shape and content of the representation. We use
four controls to make comparisons across it more informative. First, we
mean-pool encoder features onto the audio-token grid so all probes operate at
the same temporal resolution. Second, we use linear probes throughout and
repeat the analysis after PCA reduces each representation to a common width
of 256 dimensions. Third, we normalise disparity by overall error, accounting for
differences in recognition difficulty. Finally, we compare the trained projector
with a randomly initialised projector of the same architecture to distinguish
the effects of training from those of the mapping itself.

\subsection{Boundary mechanism}
\label{ssec:mechanism}

To examine how projector outputs relate to text embeddings, we measure the
cosine distance from each audio token to its nearest LLM input embedding and
the share of nearest neighbours that are English
wordpieces~\cite{ogunremi2025transcribe}. We also collapse repeated neighbours
and compute the character error rate of the resulting sequence. This tests
whether nearest-token lookup yields a plausible noisy transcript of the kind
discussed in~\cite{burdisso2026text}.

\section{Experimental setup}
\label{sec:setup}

\noindent\textbf{Evaluation panel.} We use shared ARCTIC prompts to control
transcript content across speakers. The panel contains 28 speakers in seven
groups: the 24 L2-ARCTIC speakers~\cite{zhao2018l2arctic}, with Arabic, Hindi,
Korean, Mandarin, Spanish, or Vietnamese as their first language, and four
US-native English speakers from CMU ARCTIC~\cite{kominek2004arctic}. Each
group contains four speakers reading the same 80 prompts, giving 2,222
utterances in total. Text is lower-cased and stripped of all but letters and
apostrophes before scoring.

\noindent\textbf{Models and training.} We pair frozen WavLM-Large~\cite{chen2022wavlm}
with frozen Qwen2.5-1.5B-Instruct~\cite{qwen2025}. The projector is a two-layer MLP with a 2048-unit hidden layer and ReLU
activation, mapping the $1024k$-dimensional downsampler output to the
1536-dimensional LLM input space; it has 7.3\,M, 13.6\,M, and 24.1\,M
parameters at $k{=}2$, 5, and 10, corresponding to audio tokens of 40, 100,
and 200\,ms. Audio tokens enter the LLM's chat template followed by the
instruction ``Transcribe the speech to text.'' We train on the 460\,h LibriSpeech train-clean
subsets~\cite{panayotov2015librispeech} (132,553 utterances, capped at 30\,s)
for three epochs, or 8,283 updates at an effective batch of 48 utterances,
using AdamW with a learning rate of $10^{-4}$, 500 warm-up steps, cosine
decay, and gradient clipping at 1.0. The 8-epoch $k{=}2$ variant changes only
the number of epochs. Transcripts are decoded greedily with at most 96 new
tokens.

\noindent\textbf{Reference system and labels.} As a behavioural reference
(S1), we decode the same audio with CTC-fine-tuned
HuBERT-Large~\cite{hsu2021hubert} using greedy decoding and no language
model. The LLM-based system is denoted S2. Frame labels come from CTC forced
alignment of the reference transcript with
wav2vec2-base~\cite{baevski2020wav2vec2}, whose 20\,ms frame grid matches
WavLM's, over a 32-symbol character vocabulary. Each audio-token window
receives the majority non-blank character among its $k$ frames, and is
labelled blank only when every frame is blank. This yields 167,925, 66,528,
and 32,719 labelled windows at $k{=}2$, 5, and 10.

\noindent\textbf{Probe training.} Each configuration has 31 measurement
points: the 24 encoder layers, \texttt{ds}, \texttt{proj}, the first two LLM
layers, and the three post-boundary points fed by the untrained projector.
The probe is a single affine layer over per-dimension
standardised features, trained with AdamW (learning rate $3{\times}10^{-3}$,
weight decay $10^{-4}$, batch size 1024) for 60 epochs under cosine decay.
Standardisation and PCA are fitted on the training fold only. The two folds
each hold out 14 speakers, two per group, so every window receives an
out-of-fold prediction.

\noindent\textbf{Label noise.} The aligner may introduce its own errors. Its
confidence is similar across groups and lowest for native English, offering
no indication that it favours the reference group. Reusing the same labels at
every point holds labelling effects constant, although alignment noise
remains.

\section{Results}
\label{sec:results}

\subsection{Recognition improves through the encoder}
\label{ssec:res-encoder}

Probe error decreases through the encoder (Fig.~\ref{fig:curve}a), indicating
that later layers make character information more accessible to a linear
classifier. Training error remains below evaluation error. Better character
prediction need not imply greater group disparity.

\subsection{No consistent increase at the boundary}
\label{ssec:res-boundary}

Relative disparity changes little across the measured path
(Fig.~\ref{fig:curve}b). Values after the boundary stay within the range
spanned by the encoder layers, and the trained projector remains close to its
untrained control, with the sign of the difference changing between raw and
matched features. Group rankings also remain largely consistent with the
final encoder layer: at $k{=}5$, three of the 21 group pairs change order
between \texttt{enc24} and \texttt{proj} (Kendall $\tau{=}0.71$), the same
number as at \texttt{ds}. Together, these observations give no clear
evidence of systematic amplification.

The raw-feature curve does show a local rise at the downsampler. At this
point, concatenation substantially increases feature width and therefore the
number of probe parameters. Training error falls to nearly zero, suggesting
overfitting. Matching feature dimensions removes the apparent rise, illustrating
how probe capacity can distort a layer-wise
comparison~\cite{hewitt2019control}.

Across the configurations in Table~\ref{tab:boundary}, disparity sometimes
rises and sometimes falls across the projector, depending on compression and
training duration. Group reordering is likewise configuration-dependent: the
strongest compression ($k{=}10$) reorders eight of 21 pairs at \texttt{proj},
whereas $k{=}2$ and $k{=}5$ reorder three or fewer. The small speaker panel limits sensitivity to subtle effects; the lack of a
consistent trend does not establish that the projector cannot affect fairness.

\subsection{Nearest-token lookup does not yield readable text}
\label{ssec:res-mech}

Projector outputs remain distant from their nearest text embeddings, with a
mean cosine distance of 0.89 at $k{=}5$ for both the trained and the untrained
projector, and little variation across groups. English wordpieces occur less
often among nearest neighbours than expected by chance: 28\% of nearest
neighbours are English wordpieces for the trained projector, against 52\% for
the untrained one. The resulting token sequence also has a character error
rate of 1.10 against the reference, worse than an empty transcript.

These observations do not support reading nearest-token sequences as
intermediate transcripts. The English-neighbour pattern
reported for larger spoken language models~\cite{ogunremi2025transcribe} thus
does not generalise to this configuration. Neither these
measures nor the probe measurements predict individual speakers' recognition
error, so nearest-token geometry offers little explanation of the group
differences.

\subsection{Individual speakers shape group insertion rates}
\label{ssec:res-behaviour}

The group averages in Table~\ref{tab:wer} suggest that insertion errors account
for much of the variation in recognition performance. Substitution and deletion
rates are similar across groups; insertion rates vary more.
Viewed alone, this could suggest that the language model leans more on its
text prior for some accents.

The speaker-level view makes that interpretation less straightforward
(Fig.~\ref{fig:speakers}). Several elevated group means are strongly influenced
by a single speaker whose insertion rate is much higher than that of the other
members. Excluding the highest speaker from each group brings every non-native
group mean to between 2.2\% and 3.4\%, close to the 2.6\% of the English
group. With only four speakers per group, individual variation can therefore
look like a broader accent pattern.

With longer training, insertions decline and group differences shrink, so
the pattern depends on system quality and speaker composition without
establishing or ruling out accent effects.

\section{Discussion}
\label{sec:conclusion}

Our analysis finds no consistent increase in group disparity as speech
representations pass through the projector. The pattern persists across the configurations examined, while group
differences in insertion errors weaken as recognition improves.

The main implication is methodological. Comparing representations across a
modality boundary requires controls for temporal resolution and probe capacity,
while interpreting group error requires attention to speaker variation.

Several limitations apply. Each configuration is a single
training run, so seed variation is not measured. The panel has four speakers
per group and read speech with shared prompts, which limits sensitivity and
domain coverage. Linear probes measure
only what is linearly accessible, and we examine one projector family and
the first two LLM layers. Larger panels, seed replication, and other
projector designs would clarify when the projector is a meaningful
intervention target.

\bibliographystyle{IEEEbib}
% 9 pt bibliography (ICASSP minimum) so the references fit on page 5.
{\small\bibliography{strings,refs}}

\end{document}